%% file: main.tex
\documentclass[10pt,twocolumn,letterpaper]{article}

\usepackage[pagenumbers]{cvpr}
\usepackage[margin=1in]{geometry}
\usepackage{indentfirst}
\usepackage{graphicx}
\usepackage{amsmath}
\usepackage{amssymb}
\usepackage{booktabs}
\usepackage{colortbl}
\usepackage{float}
\usepackage[above,below]{placeins}

\definecolor{cvprblue}{rgb}{0.21,0.49,0.74}
\definecolor{tableBest}{HTML}{A9D18E}
\definecolor{tableSecond}{HTML}{E2EFDA}
\usepackage[breaklinks,colorlinks,allcolors=cvprblue,hypertexnames=false]{hyperref}

\title{R\textsuperscript{3}-Seg: Relate, Refine, and Retrospect\\
for Open-Vocabulary Road-Scene Segmentation}

\input{authors}
\hypersetup{
  pdftitle={R3-Seg: Relate, Refine, and Retrospect for Open-Vocabulary Road-Scene Segmentation},
  pdfauthor={Dianyu Yin, Guanxi Fu, Mengfan Liu, Xuefei Yu, Hesheng Wang}
}

\makeatletter
\patchcmd{\@maketitle}{\vskip .375in}{\vskip 0pt}{}{}
\patchcmd{\@maketitle}{\vspace*{24pt}}{\vspace*{8pt}}{}{}
\patchcmd{\abstract}{\vspace*{12pt}}{\vspace*{7.2pt}}{}{}
\patchcmd{\endabstract}{\vspace*{12pt}}{}{}{}
\g@addto@macro\@maketitle{%
  \vspace{-18pt}
  \begingroup
  \centering
  \captionsetup{hypcap=false,skip=2pt}
  \includegraphics[width=0.94\textwidth]{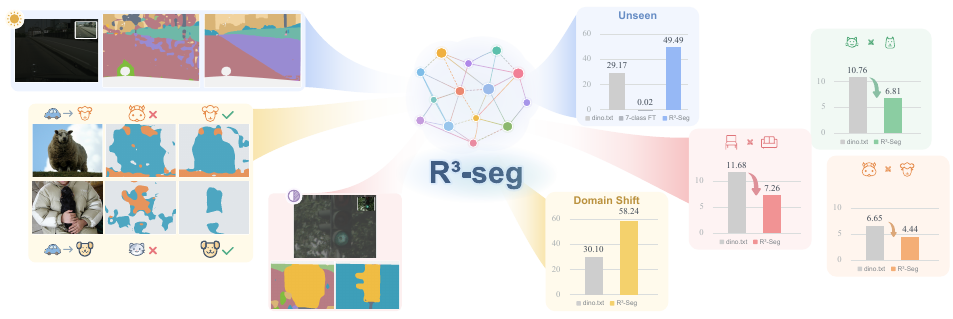}
  \captionof{figure}{\textbf{R\textsuperscript{3}-Seg: robustness and cross-domain transfer.} \textbf{Left:} selected qualitative comparisons under reduced brightness (blue) and contrast (pink), together with two Cityscapes-to-VOC transfer examples (yellow). Prediction pairs show dino.txt (left) and $\mathrm{R}^{3}$-Seg (right). \textbf{Right:} \emph{Unseen} reports Cityscapes unseen-class mIoU ($\uparrow$), comparing pretrained dino.txt, seven-class fine-tuning, and our model. The three VOC class-pair plots report pairwise confusion rates ($\downarrow$), illustrating improved discrimination between semantically similar categories. \emph{Domain Shift} reports the unweighted mean mIoU over ACDC, BDD100K, and Mapillary Vistas ($\uparrow$). All transfer results are obtained without target-dataset fine-tuning. Scores are percentages.}
  \label{fig:teaser}
  \par\endgroup
  \vspace{2pt}
}
\makeatother

\begin{document}
\raggedbottom
\maketitle

% 摘要：概述问题、方法和主要结果。
\begin{abstract}
Open-vocabulary road-scene segmentation, gaining much attention in autonomous driving recently, requires generalization to both \textbf{unseen categories} and \textbf{new visual domains}. 
However, appearance shifts can disrupt the pretrained alignment between pixel features and category semantics.
Supervision over a limited set of categories can also bias adaptation toward supervised classes.
To address these challenges, we propose \textbf{R\textsuperscript{3}-Seg}, a model that uses category relations to transfer semantic knowledge 
beyond supervised classes, while preserving pretrained pixel-semantic alignment.
It integrates a graph attention network, refinement of pixel-category alignment, and cross-view knowledge retrospection to enhance cross-domain and unseen-category generalization.
Across the Cityscapes, ACDC, BDD100K, and Mapillary Vistas datasets, $\mathrm{R}^{3}$-Seg obtains average mIoUs of \textbf{59.92\% and 62.07\%} under the inductive and transductive protocols, respectively.
Both averages are the highest among the compared methods.
Meanwhile, $\mathrm{R}^{3}$-Seg retains over \textbf{95\%} of its clean-input mIoU under an 80\% reduction in either brightness or contrast, which demonstrates strong stability and robustness.
\end{abstract}

% 引言：介绍问题、动机和主要贡献。
\section{Introduction}
\label{sec:introduction}

Semantic segmentation supports visual perception for autonomous driving by segmenting objects and regions in road scenes at the pixel level. 
In real-world scenes, reliable segmentation models should be capable of adapting to changing environments and recognizing unfamiliar objects beyond those annotated during training.
However, due to variations in weather, illumination, and location, the visual--language alignment established during pretraining can be easily disrupted~\cite{zhao2026ovdg}, while supervision over a limited set of categories can bias task adaptation toward the training vocabulary~\cite{zhou2023zegclip}. 
These challenges highlight the need for open-vocabulary semantic segmentation methods that generalize to both new environments and unseen categories.

Recent OVSS methods have improved the quality of domain-shift segmentation through prompt tuning of pretrained models and refinement of pixel--text similarity maps.
These advances support recognition beyond annotated categories and improve robustness to domain shifts~\cite{zhou2023zegclip,zhao2026ovdg}.
However, these approaches do not fully exploit the rich semantic information encoded in category text representations, particularly the relationships between different categories that could support vocabulary generalization.
A central challenge is to generalize relational patterns learned from seen categories to support semantic knowledge transfer to unseen categories.
This transfer should also preserve original reliable pixel-level visual--language alignment.

To address these challenges, we propose $\mathrm{R}^{3}$-Seg, a unified framework that integrates vocabulary transfer, dense visual--language correspondence, and scene transfer.
The main contributions of $\mathrm{R}^{3}$-Seg are as follows:
\begin{itemize}
    \item We develop relation-guided vocabulary expansion to support recognition of categories beyond the annotated training set.
    \item We combine scene adaptation with spatial and semantic refinement to improve segmentation consistency and reduce ambiguity between categories.
    \item We introduce knowledge retrospection to preserve pretrained semantics and support generalization to new visual domains.
\end{itemize}

We evaluate $\mathrm{R}^{3}$-Seg on Cityscapes, ACDC, BDD100K, and Mapillary Vistas using pixel annotations for only seven Cityscapes categories. 
Under the inductive protocol (unseen class names withheld during training), $\mathrm{R}^{3}$-Seg obtains mIoU scores of 64.96\%, 57.40\%, 54.26\%, and 63.07\% on the four datasets respectively.
It achieves state-of-the-art mIoU among the compared methods on all four datasets, exceeding the strongest compared baseline by an average of 2.97 percentage points.
Under the transductive protocol (unseen class names available during training), the average reaches 62.07\%, exceeding the strongest compared transductive baseline, CAT-Seg, by 10.81 percentage points.
Further photometric stress tests on Cityscapes show that $\mathrm{R}^{3}$-Seg retains over 95\% of its clean-input mIoU under 80\% reductions in brightness or contrast, which demonstrates its adaptability to these photometric perturbations.

% 相关工作：介绍相关研究及本文与已有工作的关系。
\section{Related work}
\label{sec:related_work}

To realize open-vocabulary road-scene segmentation across changing environments and unseen categories, 
we need to address three key aspects: vocabulary transfer through semantic relations, visual--language correspondence, 
and scene transfer and knowledge preservation. We review existing studies along these three directions.

\subsection{Vocabulary Transfer through Semantic Relations}
\label{sec:related_vocabulary}

Vocabulary transfer requires representations for categories without pixel-level supervision.
Existing studies have utilized rich semantic text meaning to distinguish categories.
For example, Dino.txt~\cite{dinotxt2025} enables language-based recognition by aligning text with frozen DINOv2 features.
HyperCLIP~\cite{hyperclip2025} adjusts text embeddings in hyperbolic space to improve open-vocabulary recognition.
PADing~\cite{padding2023} synthesizes unseen-class features from semantic representations. 
KG-OVRSeg~\cite{kg_ovs2026}, working on a knowledge graph,
reduces semantic ambiguity by removing overlapping nodes from class subgraphs
and averaging the remaining node embeddings, without relation-conditioned message passing.

These studies highlight the role of semantic representations in generalizing beyond annotated categories.
However, these approaches do not fully exploit the distinct semantics of different
inter-category relations for further generalization to unseen categories. 
Our approach addresses this limitation through predicate-aware graph propagation, where relation types explicitly guide knowledge transfer between categories.

\begin{figure*}[!t]
\centering
\includegraphics[width=\textwidth]{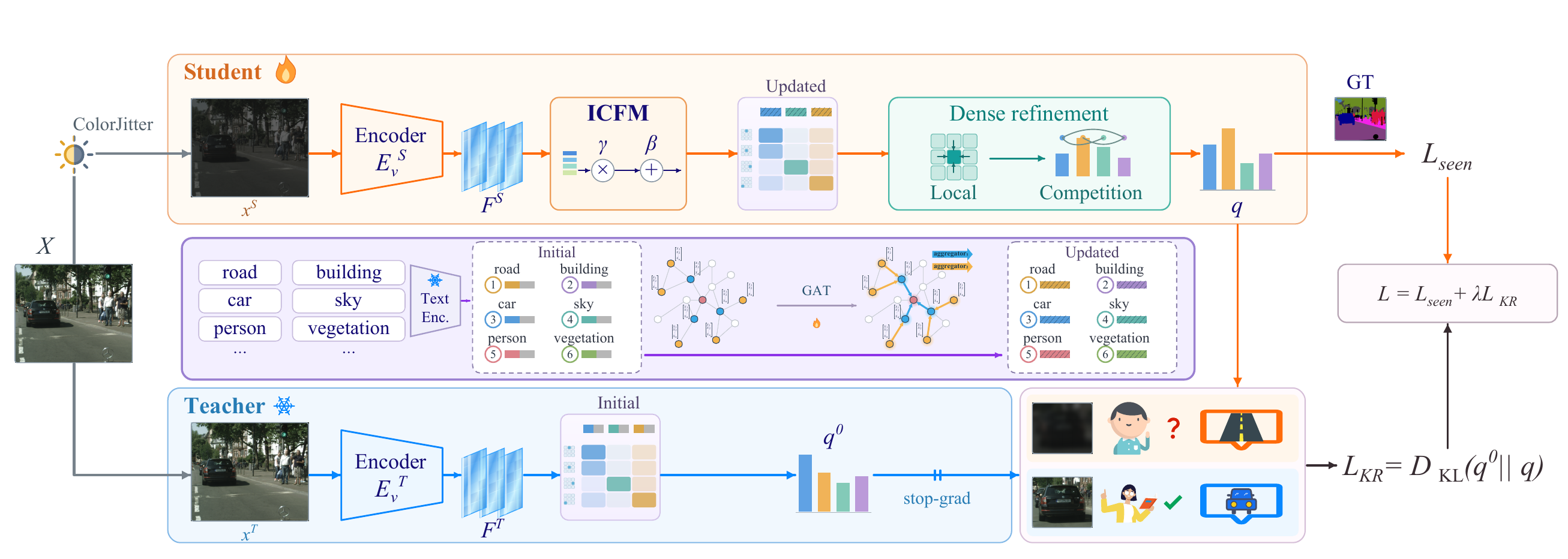}
\caption{Training overview of $\mathrm{R}^{3}$-Seg. From the same crop, the frozen teacher receives the clean view $x^T$ and the student receives a photometrically perturbed view $x^S$. The teacher uses category embeddings from the frozen dino.txt text encoder for pixel--text matching. For the student, these embeddings are refined by a predicate-aware graph attention network (GAT) into student class prototypes (\textbf{R}elate). Image-conditioned feature modulation (ICFM) adapts student features before pixel--text matching; local refinement and category competition then produce class distributions $q$ (\textbf{R}efine). Matrix rows and columns represent pixels and categories, respectively. The teacher distribution $q^0$ is detached (stop-grad) and supplies soft targets for knowledge retrospection $\mathcal L_{\mathrm{KR}}$ via pixel-wise KL divergence (\textbf{R}etrospect). Ground-truth annotations supervise seen classes through $\mathcal L_{\mathrm{seen}}$. Snowflakes and flames denote frozen and trainable parameters.}
\label{fig:method_overview}
\end{figure*}

\subsection{Dense Visual--Language Correspondence}
\label{sec:related_correspondence}

Dense visual--language correspondence refers to matching visual features at each pixel with text representations of candidate categories. 
Establishing reliable correspondence requires resolving spatially fragmented segmentation and ambiguity among competing categories. 
Some studies improve pixel--text alignment through multilevel features or multiple text prompts. Cascade-CLIP~\cite{cascadeclip2024} aligns multilevel visual features with text embeddings through cascaded decoding. 
OTSeg~\cite{otseg2024} uses optimal transport to match multiple text prompts with pixels. Other studies improve dense correspondence through cost-volume modeling. CAT-Seg~\cite{catseg2024} aggregates image--text similarities across spatial and class dimensions. 
DPSeg~\cite{dpseg2025} combines textual and visual prompts to construct cost volumes and guide decoding. 

Another line of work uses spatial structure and context to refine visual representations. VR-CLIP~\cite{vrclip2026} combines local spatial modeling with semantic guidance. 
CorrCLIP~\cite{corrclip2025} reconstructs patch correlations to improve spatial consistency. CASS~\cite{cass2025} distills spectral graph structure to capture object-level context. These approaches already exploit spatial or category interactions; our focus is class-shared local refinement followed by text-guided comparison of alternative category evidence at each position.

\subsection{Scene Transfer and Knowledge Preservation}
\label{sec:related_scene}

Scene transfer must accommodate appearance changes while retaining pretrained semantic responses.
ZegCLIP~\cite{zhou2023zegclip} reduces seen-class overfitting through lightweight adaptation of CLIP for dense prediction. 
CP-CLIP~\cite{cpclip2026} preserves pretrained generalization through image-conditioned parameter generation and orthogonal adaptation.
Related knowledge-transfer methods, including CLIP-DINOiser~\cite{clipdinoiser2024} and DeCLIP~\cite{declip2025}, use spatial priors, which is provided by visual foundation models to improve language-aligned dense representations.
For urban-scene domain generalization, $S^2$-Corr~\cite{zhao2026ovdg} explicitly refines correlations corrupted by distribution shifts. These studies highlight the importance of preserving pretrained knowledge for generalization across visual environments. Our work complements these directions with cross-view knowledge retrospection: a frozen teacher provides a semantic reference on a clean view, while the student learns from a geometrically aligned photometric perturbation.

% 方法：介绍本文提出的方法；需要时自行添加 subsection。
\section{Method}
\label{sec:method}

\subsection{Problem Setup}
\label{sec:method_overview}

We study open-vocabulary road-scene segmentation using pixel annotations for seven seen classes $\mathcal{C}_s$ in Cityscapes dataset. 
Evaluation covers all 19 classes $\mathcal{C}_{\mathrm{ev}}=\mathcal{C}_s\cup\mathcal{C}_u$ on Cityscapes 
validation and other three domain-shift target datasets not used for training,
with $\mathcal{C}_s\cap\mathcal{C}_u=\varnothing$. 
Let $\mathcal{C}_{\mathrm{aux}}$ denote manually chosen text-only category names outside $\mathcal{C}_s\cup\mathcal{C}_u$. These categories have no image annotations and need not appear in training images.
To keep the inductive setting fair, we manually inspect $\mathcal C_{\mathrm{aux}}$ before evaluation and remove names that directly reveal an unseen category, including exact matches and obvious lexical or semantic variants.
\begin{itemize}
    \item \textbf{Inductive.} $\mathcal{C}_{\mathrm{tr}}^{\mathrm{I}}=\mathcal{C}_s\cup\mathcal{C}_{\mathrm{aux}}$. $\mathcal{C}_u$ names are introduced only at inference.
    \item \textbf{Transductive.} $\mathcal{C}_{\mathrm{tr}}^{\mathrm{T}}=\mathcal{C}_s\cup\mathcal{C}_u$. $\mathcal{C}_u$ names are available during task-specific training, but these categories receive no pixel annotations.
\end{itemize}

\subsection{Vocabulary Transfer via Relation Propagation}
\label{sec:method_graph}

To transfer relational knowledge from seen to unseen categories, we use a predicate-aware graph attention network (GAT)~\cite{gat2018} to build semantic connections between different categories.
Category names and relation predicates are encoded by the dino.txt text encoder, denoted by $\mathbf{t}_c$ and $\mathbf{q}_r$ respectively.
A directed edge $e=(i,r,j)$ represents the relation of type $r$ pointing from category $i$ to category $j$.
Appendix~\ref{app:graph_details} details the graph construction.
Predicate information conditions both the attention weights and the transmitted messages. We write
\begin{equation}
\begin{aligned}
\mathbf{g}_r &=\operatorname{LayerNorm}(\mathbf{W}_{\mathrm{rel}}\mathbf{q}_r+\mathbf{b}_r),\\
\alpha_e &=\operatorname{softmax}\!\left(
f_{\mathrm{att}}(\mathbf{t}_i,\mathbf{t}_j,\mathbf{g}_r)\right),\\
\mathbf{m}_e &=\mathbf{W}_{\mathrm{node}}\mathbf{t}_i\odot
\left[1+\tanh(\mathbf{W}_{\mathrm{gate}}\mathbf{g}_r)\right].
\end{aligned}
\label{eq:method_predicate_conditioning}
\end{equation}
Here, $\mathbf{b}_r$ is a learnable embedding for predicate $r$, and
$f_{\mathrm{att}}$ is a learned scoring function that computes how much attention $\mathbf{t}_j$ should pay to its neighbour $\mathbf{t}_i$. Using these attention weights to aggregate information from neighbouring nodes,
we then update each node's embedding as:
\begin{equation}
\mathbf{t}'_j=\mathbf{t}_j+
\sum_{e\in\mathcal{I}(j)}\alpha_e\,\mathbf{m}_e.
\label{eq:method_prototype_update}
\end{equation}

\begin{figure}[H]
\centering
\includegraphics[width=\columnwidth]{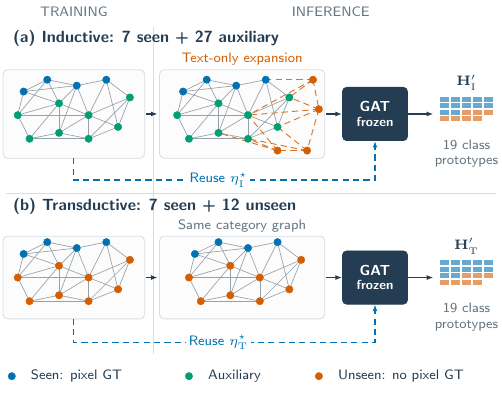}
\caption{Graph structures for inductive and transductive inference. Inductive inference adds unseen nodes and text-only relations. Transductive inference retains the training graph. Each setting reuses its own trained GAT parameters.}
\label{fig:graph_protocol_comparison}
\end{figure}

\paragraph{Adding new categories.}
\label{sec:method_expansion}
At inference (Figure~\ref{fig:graph_protocol_comparison}), we add unseen nodes to our graph network and connect them to seen nodes using only relation types defined during training.
We then reuse the trained GAT to compute class prototypes for the expanded vocabulary.

\subsection{Scene--Vocabulary Correspondence}
\label{sec:method_visual_modulation}

\paragraph{ICFM.}
To adapt visual features to appearance changes, we use \emph{image-conditioned feature modulation} (ICFM) before visual--text matching. Given a window's patch features $\mathbf F\in\mathbb R^{d\times H_p\times W_p}$, we generate channel-wise modulation coefficients:
\begin{equation}
[\boldsymbol\gamma;\boldsymbol\beta]
=\operatorname{Proj}(\mathbf F),
\label{eq:icfm_parameters}
\end{equation}
Here, $\operatorname{Proj}$ is a lightweight projection network that outputs two $d$-dimensional modulation vectors. The feature map is then modulated as
\begin{equation}
\mathbf F'=\big[1+\sigma(\boldsymbol\gamma)\big]\odot\mathbf F+\boldsymbol\beta,
\label{eq:icfm_modulation}
\end{equation}
where $\sigma$ is sigmoid. The coefficients are shared across spatial positions and recomputed for each image window.

\paragraph{Visual--text matching.}
We compute pixel--category similarities using cosine similarity:
\begin{equation}
C_{pc}=\operatorname{cos}(\mathbf F'_p,\mathbf t'_c),
\label{eq:method_pixel_matching}
\end{equation}
where $\mathbf F'_p$ denotes the modulated visual feature corresponding to pixel $p$, and $\mathbf t'_c$ is the updated prototype of class $c$.

\paragraph{Local refinement and category competition.}
Let $\mathbf C$ denote the initial pixel--class similarity maps. We first downsample these maps:
\begin{equation}
\mathbf C^{\downarrow}=\operatorname{AvgPool}_{4\times4}(\mathbf C).
\label{eq:method_refinement_downsampling}
\end{equation}
For each category $c$, a shared local network extracts features $\mathbf L_c$ and predicts a correction $\Delta\mathbf C_c^{\mathrm{loc}}=\mathcal R_{\mathrm{loc}}(\mathbf C_c^{\downarrow})$, which is upsampled and added to the original map:
\begin{equation}
\mathbf R_c=\mathbf C_c+\alpha_{\mathrm{loc}}\,
\operatorname{Up}\!\left(\Delta\mathbf C_c^{\mathrm{loc}}\right).
\label{eq:method_classwise_local_refinement}
\end{equation}

We then downsample the refined maps before category competition:
\begin{equation}
\mathbf R^{\downarrow}=\operatorname{AvgPool}_{4\times4}(\mathbf R).
\label{eq:method_competition_downsampling}
\end{equation}
At each position $p$, we use local features $\mathbf L_p$ and the prototype matrix $\mathbf H'$ stacking $\mathbf t'_c$. Learned feature mappings form the attention inputs:
\begin{equation}
\begin{aligned}
\mathbf Q_p&=\operatorname{Proj}_Q(\mathbf R^{\downarrow}_p,\mathbf L_p,\mathbf H'),\\
\mathbf K_p&=\operatorname{Proj}_K(\mathbf R^{\downarrow}_p,\mathbf L_p,\mathbf H'),\\
\mathbf V_p&=\operatorname{Proj}_V(\mathbf R^{\downarrow}_p,\mathbf L_p).
\end{aligned}
\label{eq:method_competition_qkv}
\end{equation}
Attention aggregates values from the other classes, and a shared projection converts the attended features into score corrections.
\begin{equation}
\mathbf C^\star=\mathbf R+\beta_{\mathrm{comp}}\,
\operatorname{Up}\!\Bigl(\operatorname{Proj}\bigl(
\operatorname{Attn}(\mathbf Q,\mathbf K,\mathbf V)\bigr)\Bigr).
\label{eq:method_refinement_pipeline}
\end{equation}
Here, $\operatorname{Up}$ is bilinear upsampling.
Each category therefore adjusts its score by considering scores and features of different competing categories at the same spatial position.
Together, these operations use spatial context and cross-category evidence to refine pixel--category alignment. 

\subsection{Scene Transfer via Knowledge Retrospection}
\label{sec:method_retrospection}

Scene adaptation should retain pretrained semantic knowledge despite domain and appearance changes.
We use frozen dino.txt~\cite{dinotxt2025} as a teacher:
it receives a clean view $x^T$, while the student receives a photometrically perturbed view of the same crop $x^S$.

The teacher directly uses class-name embeddings as class prototypes, while the student uses relation-aware prototypes refined by the GAT to generate predictions with the dense prediction modules described above.

\begin{figure}[!htbp]
\centering
\includegraphics[width=\columnwidth]{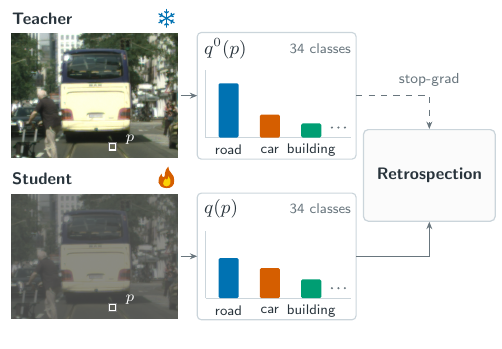}
\caption{Pixel-wise knowledge retrospection. \textbf{Inductive (shown):} teacher and student match class distributions over 7 seen and 27 auxiliary categories. \textbf{Transductive:} they match class distributions over 7 seen and 12 unseen categories. 
}
\label{fig:teacher_student_views}
\end{figure}

We convert the teacher's and student's prediction scores over the training vocabulary $\mathcal C_{\mathrm{tr}}$ into pixel-level category distributions $q_p^0$ and $q_p$, respectively.
Then, the teacher's distributions are distilled into the student model to preserve semantic feature extraction ability. The retrospection loss is defined as
\begin{equation}
\mathcal L_{\mathrm{KR}}
 =\frac{\tau^2}{|\Omega|}\sum_{p\in\Omega}
 D_{\mathrm{KL}}\!\left(q_p^0\,\|\,q_p\right).
\label{eq:method_retrospection_loss}
\end{equation}
Here, $\Omega$ includes all original image pixels and excludes padding. 
The frozen teacher supplies a stable semantic reference for the student model to update its parameters across appearance changes without additional pixel annotations. Figure~\ref{fig:teacher_student_views} illustrates the aligned views and pixel-wise soft targets.

\paragraph{Overall objective.}
The GAT, ICFM, local refinement, and category competition jointly shape the student predictions and are optimized through both seen-class supervision and knowledge retrospection:
\begin{equation}
\mathcal L=\mathcal L_{\mathrm{seen}}+\lambda\mathcal L_{\mathrm{KR}},
\label{eq:method_training_objective}
\end{equation}
where $\mathcal L_{\mathrm{seen}}$ is cross-entropy normalized over $\mathcal C_s$ on labeled seen pixels.
Appendix~\ref{app:training_procedure} summarizes the training procedure.

% 实验：介绍实验设计、结果及分析；需要时自行添加 subsection。
\FloatBarrier
\section{Experiments}
\label{sec:experiments}

We evaluate cross-domain and unseen-category segmentation using dino.txt~\cite{dinotxt2025}, with DINOv2 ViT-L/14 as the visual backbone.

\begin{figure}[!t]
\centering
\includegraphics[width=\columnwidth]{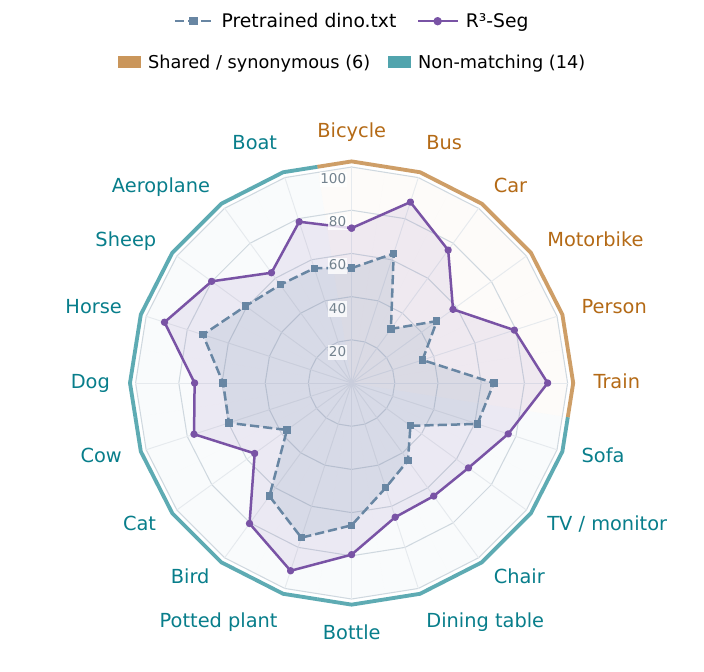}
\caption{Class-wise IoU (\%) on VOC 2012 val. Orange denotes shared names or synonyms; teal denotes non-matching Cityscapes classes. Both models use DINOv2-L/14 and matched inference settings without VOC fine-tuning.}
\label{fig:cityscapes_to_voc_transfer}
\end{figure}

\begin{table*}[!t]
\centering
\caption{Road-scene segmentation; $\mathrm{R}^{3}$-Seg results average three seeds in both settings. Overall 19-class mIoU is the primary metric; $S$ and $U$ denote seen and unseen mIoU, respectively. Avg. is the unweighted mean mIoU across the four datasets. Darker and lighter green indicate the best and second-best results in each column within each setting, respectively.}
\label{tab:road_inductive_transductive}
\small
\setlength{\tabcolsep}{5.2pt}
\renewcommand{\arraystretch}{1.12}
\resizebox{\textwidth}{!}{%
\begin{tabular}{@{}ll*{13}{r}@{}}
\toprule
Method & Backbone & \multicolumn{3}{c}{\textbf{Cityscapes}} & \multicolumn{3}{c}{\textbf{ACDC}} & \multicolumn{3}{c}{\textbf{BDD100K}} & \multicolumn{3}{c}{\textbf{Mapillary Vistas}} & \textbf{Avg.} \\
\cmidrule(lr){3-5}\cmidrule(lr){6-8}\cmidrule(lr){9-11}\cmidrule(lr){12-14}\cmidrule(lr){15-15}
& & \textbf{mIoU} & $S$ & $U$ & \textbf{mIoU} & $S$ & $U$ & \textbf{mIoU} & $S$ & $U$ & \textbf{mIoU} & $S$ & $U$ & \textbf{mIoU} \\
\midrule
\multicolumn{15}{@{}l}{\textbf{\textit{Inductive}}} \\
\midrule

CAT-Seg~\cite{catseg2024} & CLIP-B/16 & 41.54 & 83.72 & 16.94 & 37.55 & 70.61 & 18.26 & 41.24 & 79.01 & 19.21 & 43.17 & 77.61 & 23.09 & 40.88 \\
CLIP-DINOiser$^\dagger$~\cite{clipdinoiser2024} & CLIP-B/16 & 30.94 & 51.72 & 18.81 & 26.35 & 40.47 & 18.12 & 31.35 & 49.77 & 20.61 & 35.40 & 55.34 & 23.77 & 31.01 \\
\addlinespace[2pt]
CAT-Seg~\cite{catseg2024} & EVA02-B/16 & 40.29 & 82.50 & 15.67 & 37.24 & 71.03 & 17.53 & 40.37 & 78.72 & 18.00 & 42.58 & 78.12 & 21.85 & 40.12 \\
$S^2$-Corr~\cite{zhao2026ovdg} & EVA02-B/16 & 54.08 & 86.77 & 35.01 & 44.90 & 74.59 & 27.59 & 50.00 & 80.72 & 32.08 & 56.16 & 81.81 & 41.20 & 51.29 \\
DeCLIP$^\dagger$~\cite{declip2025} & EVA02-B/16 & 33.11 & 48.00 & 24.42 & 29.74 & 41.53 & 22.86 & 32.27 & 47.20 & 23.56 & 37.14 & 50.85 & 29.14 & 33.07 \\
\addlinespace[2pt]
CAT-Seg~\cite{catseg2024} & EVA02-L/14 & 47.20 & 84.70 & 25.33 & 46.13 & 77.79 & 27.67 & 46.05 & 81.70 & 25.25 & 49.27 & 81.22 & 30.64 & 47.17 \\
$S^2$-Corr~\cite{zhao2026ovdg} & EVA02-L/14 & \cellcolor{tableSecond}59.46 & \cellcolor{tableSecond}89.00 & \cellcolor{tableSecond}42.23 & \cellcolor{tableSecond}54.56 & \cellcolor{tableSecond}82.74 & \cellcolor{tableSecond}38.12 & \cellcolor{tableSecond}53.71 & \cellcolor{tableSecond}84.16 & \cellcolor{tableSecond}35.94 & \cellcolor{tableSecond}60.06 & \cellcolor{tableSecond}84.92 & \cellcolor{tableSecond}45.56 & \cellcolor{tableSecond}56.95 \\
\addlinespace[2pt]
Pretrained dino.txt$^\ddagger$~\cite{dinov32025} & DINOv3-L/16 & 36.87 & 41.99 & 33.88 & 31.15 & 30.00 & 31.82 & 32.15 & 39.89 & 27.64 & 37.26 & 45.07 & 32.71 & 34.36 \\
Pretrained dino.txt~\cite{dinotxt2025} & DINOv2-L/14 & 30.53 & 32.85 & 29.17 & 30.10 & 36.77 & 26.20 & 27.69 & 39.22 & 20.97 & 32.51 & 42.19 & 26.86 & 30.21 \\
Talk2DINO~\cite{talktodino_2025} & DINOv2-L/14 & 47.79 & 76.10 & 31.28 & 44.82 & 70.48 & 29.86 & 43.00 & 71.92 & 26.13 & 48.13 & 72.61 & 33.85 & 45.94 \\
\textbf{$\mathrm{R}^{3}$-Seg} & DINOv2-L/14 & \cellcolor{tableBest}\textbf{64.96} & \cellcolor{tableBest}\textbf{91.49} & \cellcolor{tableBest}\textbf{49.49} & \cellcolor{tableBest}\textbf{57.40} & \cellcolor{tableBest}\textbf{83.89} & \cellcolor{tableBest}\textbf{41.94} & \cellcolor{tableBest}\textbf{54.26} & \cellcolor{tableBest}\textbf{84.32} & \cellcolor{tableBest}\textbf{36.72} & \cellcolor{tableBest}\textbf{63.07} & \cellcolor{tableBest}\textbf{85.72} & \cellcolor{tableBest}\textbf{49.85} & \cellcolor{tableBest}\textbf{59.92} \\
\midrule
\multicolumn{15}{@{}l}{\textbf{\textit{Transductive}}} \\
\midrule
CAT-Seg~\cite{catseg2024} & CLIP-B/16 & 47.99 & 87.06 & 25.20 & 41.12 & 73.58 & 22.18 & \cellcolor{tableSecond}47.42 & 81.28 & \cellcolor{tableSecond}27.66 & 49.19 & 82.12 & 29.98 & 46.43 \\
CAT-Seg~\cite{catseg2024} & EVA02-L/14 & \cellcolor{tableSecond}55.21 & 87.88 & \cellcolor{tableSecond}36.15 & \cellcolor{tableSecond}50.46 & \cellcolor{tableSecond}81.18 & \cellcolor{tableSecond}32.54 & 47.06 & \cellcolor{tableSecond}83.69 & 25.70 & \cellcolor{tableSecond}52.30 & \cellcolor{tableSecond}84.20 & \cellcolor{tableSecond}33.70 & \cellcolor{tableSecond}51.26 \\
MaskCLIP+~\cite{maskclip2022} & R101+CLIP-R50 & 48.51 & \cellcolor{tableSecond}89.83 & 24.41 & 33.39 & 67.44 & 13.52 & 34.83 & 73.27 & 12.40 & 38.58 & 75.35 & 17.14 & 38.83 \\
MAFT~\cite{maft2023} & R101+CLIP-B/16 & 26.00 & 60.66 & 5.78 & 17.51 & 36.92 & 6.18 & 22.45 & 45.46 & 9.03 & 26.49 & 53.53 & 10.72 & 23.11 \\
MAFT+~\cite{maftplus2024} & ConvNeXt-B & 42.84 & 86.71 & 17.25 & 36.40 & 74.15 & 14.39 & 40.19 & 79.85 & 17.06 & 42.90 & 78.83 & 21.95 & 40.58 \\
Talk2DINO~\cite{talktodino_2025} & DINOv2-L/14 & 46.31 & 76.23 & 28.86 & 43.31 & 69.83 & 27.84 & 42.23 & 71.71 & 25.03 & 47.09 & 72.35 & 32.36 & 44.74 \\
\textbf{$\mathrm{R}^{3}$-Seg} & DINOv2-L/14 & \cellcolor{tableBest}\textbf{67.94} & \cellcolor{tableBest}\textbf{91.32} & \cellcolor{tableBest}\textbf{54.30} & \cellcolor{tableBest}\textbf{59.40} & \cellcolor{tableBest}\textbf{83.59} & \cellcolor{tableBest}\textbf{45.29} & \cellcolor{tableBest}\textbf{55.62} & \cellcolor{tableBest}\textbf{83.90} & \cellcolor{tableBest}\textbf{39.12} & \cellcolor{tableBest}\textbf{65.31} & \cellcolor{tableBest}\textbf{85.88} & \cellcolor{tableBest}\textbf{53.31} & \cellcolor{tableBest}\textbf{62.07} \\
\bottomrule
\end{tabular}
}
\vspace{3pt}
\begin{minipage}{\textwidth}
\footnotesize
$\dagger$ CLIP-DINOiser uses DINO-B/16 for training supervision, while DeCLIP uses DINOv2-B/14 for distillation.
$\ddagger$ Fixed pretrained DINOv3-based dino.txt, evaluated without Cityscapes fine-tuning.
Transductive baselines follow the corresponding published methods and implementations adapted to Cityscapes CS-7. Methods such as $S^2$-Corr do not support this transductive protocol and are therefore omitted.
\end{minipage}
% 收紧主表说明与下方正文之间的局部间距。
\vspace{-6pt}
\end{table*}

\subsection{Experimental Protocol}
\label{sec:experimental_protocol}

\paragraph{Datasets and supervision.}
We train on 2,975 Cityscapes~\cite{cityscapes2016} images using pixel labels for seven classes: road, sidewalk, building, vegetation, sky, person, and car. Other pixels are ignored by the supervised loss. 
Then, we evaluate without further fine-tuning on Cityscapes (500 images), ACDC~\cite{sakaridis2021acdc} (1,600), BDD100K~\cite{bdd100k2020} (1,000), and Mapillary Vistas~\cite{mapillary2017} (2,000), using a common 19-class label space and excluding void and unmapped pixels.

\paragraph{Settings and evaluation metrics.}
Inductive training uses seven pixel-annotated classes (seen classes) and 27 auxiliary text-only classes. The auxiliary vocabulary excludes the twelve unseen target names.
Transductive training uses all 19 class names, with pixel annotations for 7 seen classes and text names for 12 unseen classes (Table~\ref{tab:transductive_graph}).
The corresponding $\mathcal C_{\mathrm{tr}}$ instantiates the training graph and defines the category channels used for knowledge retrospection.

Under both settings, all metrics use the same joint 19-class predictions and confusion matrices accumulated over valid pixels:
\begin{equation}
\begin{aligned}
\mathrm{IoU}_c
 &=\frac{\mathrm{TP}_c}
 {\mathrm{TP}_c+\mathrm{FP}_c+\mathrm{FN}_c},\\
\mathrm{mIoU}(\mathcal A)
 &=\frac{100}{|\mathcal A|}
 \sum_{c\in\mathcal A}\mathrm{IoU}_c.
\end{aligned}
\label{eq:experimental_miou}
\end{equation}
Overall 19-class mIoU is the primary metric. We also report $S=\mathrm{mIoU}(\mathcal C_s)$ and $U=\mathrm{mIoU}(\mathcal C_u)$ over the seven seen and twelve unseen categories.

\paragraph{Training and inference.}
We train for 10 epochs on two NVIDIA A100 GPUs with a total batch size of 2. Graphs use text alone and remain fixed, together with model parameters, during visual inference.
Further training details appear in Appendix~\ref{app:method_details}.

\subsection{Comparison with Existing Methods}
\label{sec:main_comparison}

Under both the inductive and transductive settings in Table~\ref{tab:road_inductive_transductive}, $\mathrm{R}^{3}$-Seg achieves the \textbf{highest mIoU among the reported methods} on all four datasets. Our model achieves an average mIoU of 59.92\% under the inductive setting and 62.07\% under the transductive setting,
outperforming the runners-up by 2.97 and 10.81 percentage points, respectively. 
Breaking down the results by seen and unseen categories shows that these advantages largely stem from our superior unseen-category performance, which surpasses the respective runners-up by 4.04 and 15.98 mIoU points on average
under the two settings, respectively.

These results demonstrate our model's flexibility across both training settings 
and its ability to segment unseen categories under domain shifts with limited categories of pixel supervision.

\begin{figure*}[!t]
\centering
% 微调定性图尺寸，为新增图消融行与分析留出正文空间。
\includegraphics[width=0.77\textwidth]{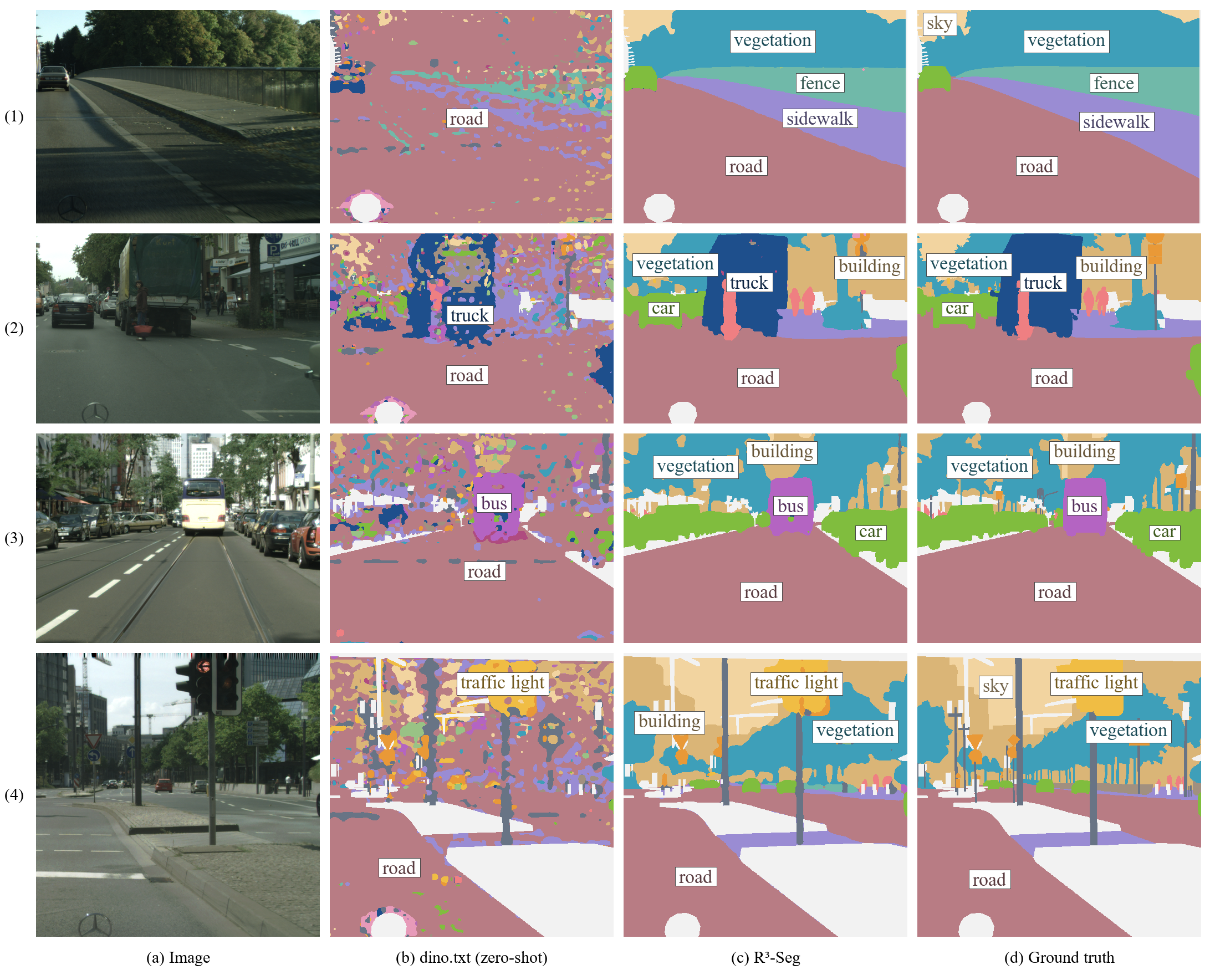}
\caption{Qualitative comparison with pretrained dino.txt without task-specific adaptation on Cityscapes validation images. Columns show (a) the image, (b) dino.txt zero-shot predictions, (c) $\mathrm{R}^{3}$-Seg predictions, and (d) ground truth. Rows highlight fence, truck, bus, and traffic light, respectively; all four are unseen categories under the CS-7 pixel-supervision protocol. Each row uses identical crops and category colors. Light gray marks ground-truth ignore pixels in all segmentation panels.}
\label{fig:qualitative_comparison}
\end{figure*}

\begin{figure}[!t]
\centering
\includegraphics[width=\columnwidth]{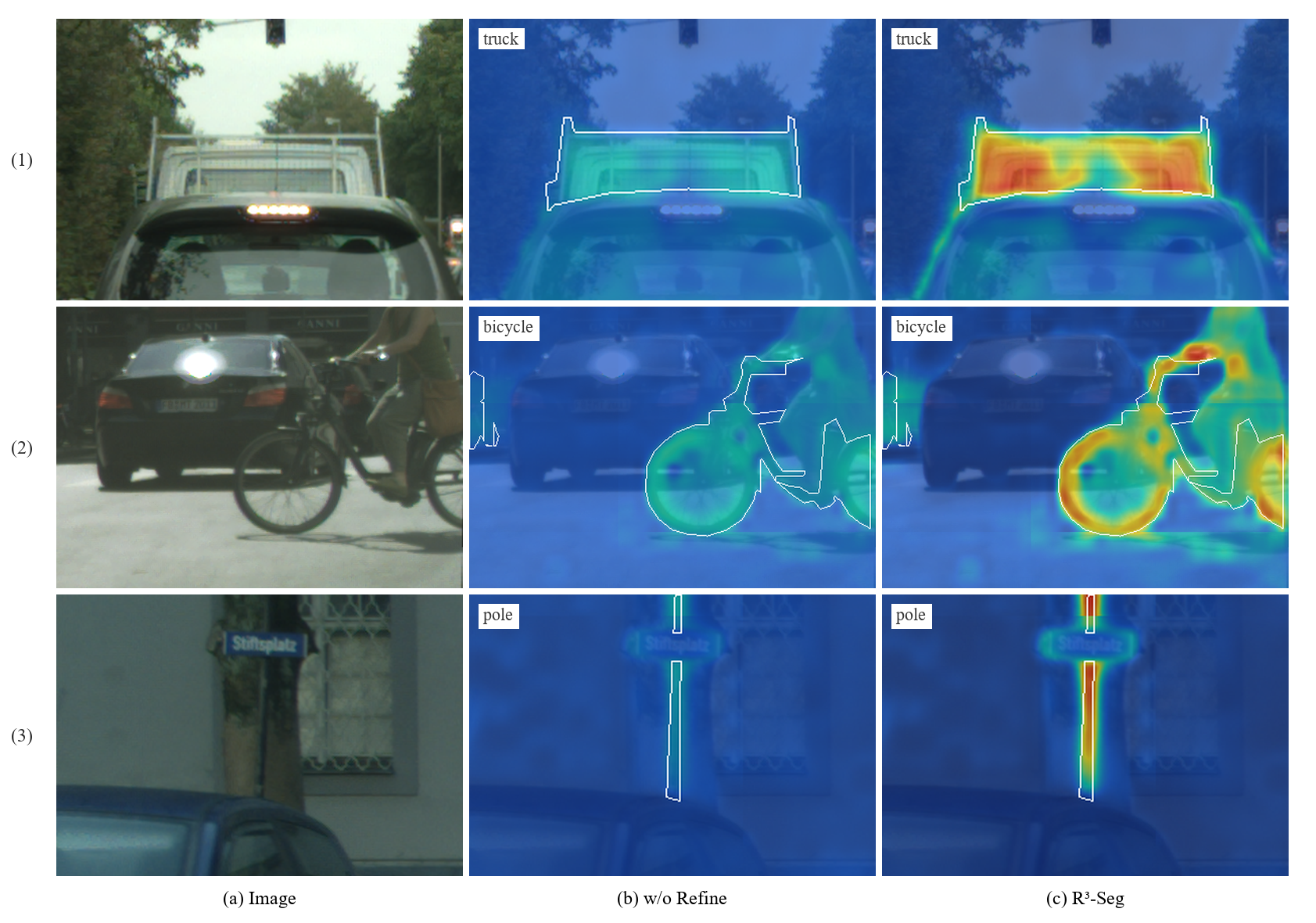}
\caption{Target-class probability maps for truck, bicycle, and pole. Columns show the input, \emph{w/o Refine}, and $\mathrm{R}^{3}$-Seg. White contours mark ground-truth boundaries.}
\label{fig:qualitative_response_maps}
% 缩小本图图注后的间距，让后续正文接入剩余栏高。
\vspace{-6pt}
\end{figure}

\subsection{Ablation Studies}
\label{sec:ablation_studies}

The following ablation, cross-dataset transfer, qualitative, and photometric stress analyses use the model trained under the inductive setting.

Table~\ref{tab:progressive_ablation_cs7} shows that supervised-only fine-tuning reaches 86.65 seen mIoU but only 0.02 unseen mIoU, indicating severe collapse on unseen categories. 
KR-based adaptation greatly mitigates this collapse, raising seen/unseen mIoU from 86.65/0.02 to 91.24/38.93, 
which benefits supervised recognition and unseen transfer.
With GAT, unseen mIoU reaches 45.76.
The ICFM configuration reaches 91.60/46.88, offering modest mIoU benefits. With local refinement and category competition, unseen mIoU rises from 46.88 to 49.49, suggesting stronger benefits for unseen discrimination. Together, these results suggest that the modules play complementary roles in different aspects of segmentation performance.
\begin{table}[!htbp]
\centering
\caption{Pretrained dino.txt and component configurations on Cityscapes val500. + Supervision uses seven-class cross-entropy. KR denotes knowledge retrospection; L+C combines local refinement and category competition. S/U use the CS-7 reporting split.}
\label{tab:progressive_ablation_cs7}
\small
\setlength{\tabcolsep}{2.5pt}
\renewcommand{\arraystretch}{1.15}
\resizebox{\columnwidth}{!}{%
\begin{tabular}{@{}lcccc*{3}{r}@{}}
\toprule
Setting & KR & GAT & ICFM & L+C & \multicolumn{3}{c}{Cityscapes19} \\
\cmidrule(lr){6-8}
& & & & & mIoU & $S$ & $U$ \\
\midrule
Pretrained dino.txt & $\times$ & $\times$ & $\times$ & $\times$ & 30.53 & 32.85 & 29.17 \\
\quad + Supervision & $\times$ & $\times$ & $\times$ & $\times$ & 31.94 & 86.65 & 0.02 \\
\quad + KR (KR34) & $\checkmark$ & $\times$ & $\times$ & $\times$ & 58.20 & 91.24 & 38.93 \\
\quad + GAT & $\checkmark$ & $\checkmark$ & $\times$ & $\times$ & 62.48 & 91.15 & 45.76 \\
\quad + ICFM & $\checkmark$ & $\checkmark$ & $\checkmark$ & $\times$ & 63.36 & \textbf{91.60} & 46.88 \\
\textbf{$\mathrm{R}^{3}$-Seg} & $\checkmark$ & $\checkmark$ & $\checkmark$ & $\checkmark$ & \textbf{64.96} & 91.49 & \textbf{49.49} \\
\bottomrule
\end{tabular}
}
\end{table}

\subsection{Graph Ablation Studies}
\label{sec:graph_shuffling}

To assess the contribution of the graph's semantic structure, we analyze graph shuffling and untyped edges in the inductive KR34+GAT configuration.
Node shuffle permutes category embeddings among fixed graph positions.
Relation shuffle randomizes directed endpoints and predicate assignments between different nodes. 
For untyped edges, all edge embeddings are treated as identical.

\begin{table}[!htbp]
\centering
\caption{Training-graph ablations for KR34+GAT on Cityscapes val500 under the inductive protocol. no GAT uses KR34 alone.}
\label{tab:graph_shuffling_cs7}
\small
\setlength{\tabcolsep}{4pt}
\renewcommand{\arraystretch}{1.15}
\begin{tabular}{@{}lrrr@{}}
\toprule
Training graph & mIoU & $S$ & $U$ \\
\midrule
no GAT & 58.20 & 91.24 & 38.93 \\
Node shuffle & 61.67 & \textbf{91.42} & 44.32 \\
Relation shuffle & 59.95 & 91.25 & 41.68 \\
Untyped edge & 62.00 & 90.93 & 45.13 \\
Original & \textbf{62.48} & 91.15 & \textbf{45.76} \\
\bottomrule
\end{tabular}
\end{table}

As shown in Table~\ref{tab:graph_shuffling_cs7}, the node- and relation-shuffled models score 1.44 and 4.08 points below the original model in unseen mIoU. 
Without predicate features, the GAT still effectively adjusts information propagation between category nodes during training.
Adding predicate features further incorporates relation semantics and spatial priors into this propagation, improving overall and unseen-class mIoU by $0.48$ and $0.63$ percentage points, respectively.
These results suggest that the semantic structure encoded in the graph supports knowledge transfer to unseen categories.

\subsection{Cross-Dataset Transfer}
\label{sec:cross_dataset_transfer}

In order to evaluate generalization to environments different from street scenes,
we conduct a domain-shift transfer test from Cityscapes to VOC, which includes animals and indoor objects.
In VOC, fourteen of the 20 classes have no same-name or synonymous counterpart 
in the Cityscapes 19-class label set and 27 auxiliary categories in the inductive setting.

For graph-based VOC inference, we construct a target graph over the 20 VOC categories using the trained relation types in Cityscapes dataset (Table~\ref{tab:voc_graph}).
All learned parameters are reused \textbf{without fine-tuning on VOC}.

With identical inference settings, $\mathrm{R}^{3}$-Seg improves mIoU from 54.70 to 75.29  (Figure~\ref{fig:cityscapes_to_voc_transfer}).
All 14 non-overlapping classes improve, with their mean IoU rising from 56.97 to 74.43. In particular, \emph{sofa} and \emph{TV/monitor}, indoor categories absent from the Cityscapes label set, gain 14.95 and 33.19 IoU points, respectively. 
These results show that adaptation on urban street scenes can also benefit indoor objects and other categories beyond the training vocabularies, demonstrating our model's strong generalization ability.

\subsection{Qualitative Results}
\label{sec:qualitative_results}

Figure~\ref{fig:qualitative_comparison} compares pretrained dino.txt with $\mathrm{R}^{3}$-Seg on four fixed Cityscapes validation examples.
With identical crops and category colors, pretrained dino.txt produces fragmented segmentation maps, 
while $\mathrm{R}^{3}$-Seg yields more coherent regions and clearer delineation of unseen categories.

\paragraph{Effect of refinement and category competition.}
Figure~\ref{fig:qualitative_response_maps} compares $\mathrm{R}^{3}$-Seg with \emph{w/o Refine} under matched inference settings. 
With local refinement and category competition enabled at inference, 
$\mathrm{R}^{3}$-Seg produces more spatially consistent target-class responses within object regions.
These two modules jointly consider local spatial context and competing category scores, promoting coherent class assignments and reducing segmentation fragmentation.

\FloatBarrier
\subsection{Photometric Stress Test}
\label{sec:photometric_stress_test}

\begin{figure}[!tbp]
\centering
\includegraphics[width=\columnwidth]{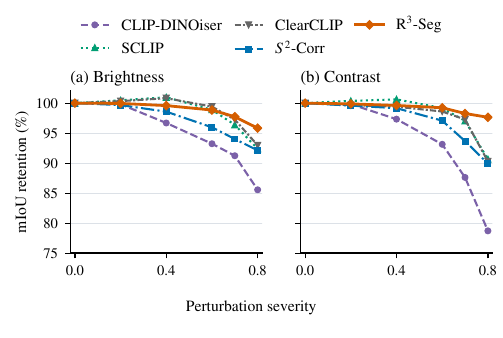}
\caption{Photometric stress test on 100 Cityscapes validation images. Curves show the percentage of each model's clean-input mIoU retained under (a) brightness and (b) contrast reduction. All curves start at $100\%$. $s$ denotes the severity of the perturbation.}
\label{fig:photometric_stress_curves}
\end{figure}

To assess model robustness to appearance changes, we evaluate the models under progressively
reduced image brightness and contrast.
Figure~\ref{fig:photometric_stress_curves} compares five frozen models (CLIP-DINOiser~\cite{clipdinoiser2024}, SCLIP~\cite{sclip2024}, ClearCLIP~\cite{clearclip2024}, $S^2$-Corr~\cite{zhao2026ovdg}, and our $\mathrm{R}^{3}$-Seg) on 100 Cityscapes validation images.
At severity $0.8$, $\mathrm{R}^{3}$-Seg retains \textbf{95.83\%} and \textbf{97.64\%} of its clean-input mIoU under brightness and contrast reduction, 
respectively. The four baselines retain only $85.56$--$92.97\%$ and $78.71$--$90.66\%$, respectively. These results highlight the robustness of $\mathrm{R}^{3}$-Seg to strong brightness and contrast perturbations (see Appendix~\ref{app:photometric_results}).

% 结论：总结工作及适用边界。
\section{Conclusion}
\label{sec:conclusion}

We presented $\mathrm{R}^{3}$-Seg, a framework for open-vocabulary road-scene segmentation under domain shifts and limited pixel supervision. 
It combines predicate-aware relation modeling, dense visual--semantic refinement, and cross-view knowledge retrospection to address domain and vocabulary shifts. 
Our model flexibly accommodates new segmentation categories.
We achieve this by extending the graph to connect new category nodes to existing nodes with trained relation types without fine-tuning.

Using pixel annotations for seven Cityscapes categories, $\mathrm{R}^{3}$-Seg achieves state-of-the-art mIoU among the compared methods on all four datasets under both the inductive and transductive settings. Cross-dataset transfer to VOC and photometric stress tests further support its ability to generalize across category vocabularies and appearance changes. These findings suggest that adaptation with limited supervision can improve dense prediction while retaining useful pretrained knowledge for categories beyond those receiving pixel annotations.
Our framework offers a potential new paradigm for segmentation foundation models to open-vocabulary segmentation with limited supervision.

Our evaluation remains restricted to benchmark-defined vocabularies and selected appearance perturbations. Future work will investigate larger and more diverse vocabularies, together with the sensitivity of graph-based inference to automatically generated semantic relations.

% LLM 使用声明：说明语言编辑、baseline 复现和自身程序调试辅助，以及后续人工检查。
\section*{LLM Usage Statement}
We used ChatGPT to assist with language polishing and grammar checking. 
We also used it to help debug code for baseline reproduction and fix errors in our own implementation. 
The authors have manually reviewed the reproduced implementations and their results.

{
    \small
    \bibliographystyle{ieeenat_fullname}
    \bibliography{main,experiments_references}
}

% 公开版正文与附录合并，交叉引用在同一份 PDF 内可跳转。
\input{supplementary}

\end{document}

%% file: authors.tex
\author{Dianyu Yin\textsuperscript{1}\setcounter{footnote}{-1}\thanks{%
  \fontsize{7.5}{9}\selectfont Dianyu Yin is with School of Automation and Intelligent Sensing, Shanghai Jiao Tong University, Shanghai, China. \mbox{\href{mailto:yindianyu@sjtu.edu.cn}{\textcolor{black}{yindianyu@sjtu.edu.cn}}}%
}, Guanxi Fu, Mengfan Liu\textsuperscript{1}, Xuefei Yu, Hesheng Wang\textsuperscript{1}\thanks{Corresponding author.}\\[3pt]
\textsuperscript{1}Shanghai Jiao Tong University (sjtu.edu.cn)
}

%% file: supplementary.tex
% !TeX root = main.tex
% 作为正文的附录共同编译；标题使用 CVPR 官方补充材料命令。
\clearpage
\setcounter{equation}{0}
\setcounter{table}{0}
\setcounter{figure}{0}
% 用 S 前缀区分附录与正文的公式、表格和图片编号。
\renewcommand{\theequation}{S\arabic{equation}}
\renewcommand{\thetable}{S\arabic{table}}
\renewcommand{\thefigure}{S\arabic{figure}}
% 统一浮动体间距，并让浮动专页从页顶开始排放。
\setlength{\textfloatsep}{10pt plus 2pt minus 2pt}
\setlength{\intextsep}{10pt plus 2pt minus 2pt}
\setlength{\floatsep}{8pt plus 2pt minus 2pt}
\setlength{\dbltextfloatsep}{10pt plus 2pt minus 2pt}
\setlength{\dblfloatsep}{8pt plus 2pt minus 2pt}
\makeatletter
\setlength{\@fptop}{0pt}
\setlength{\@dblfptop}{0pt}
\setlength{\@fpsep}{10pt}
\setlength{\@dblfpsep}{10pt}
% 一级标题显示 Appendix A；交叉引用只保留 A，子节仍为 A.1。
\def\@seccntformat#1{%
  \ifstrequal{#1}{section}{Appendix~\csname the#1\endcsname\quad}%
    {\csname the#1\endcsname\quad}}
\makeatother
\maketitlesupplementary
\input{appendix}

%% file: appendix.tex
\appendix
\section{Training Procedure}
\label{app:training_procedure}

Algorithm~S1 summarizes the training procedure. The graph uses vocabulary $\mathcal C_{\mathrm{tr}}$, with pixel supervision restricted to $\mathcal C_s\subseteq\mathcal C_{\mathrm{tr}}$.

% 单栏展示训练伪代码；长步骤分行，保留原有两层循环及全部计算。
\noindent\begin{minipage}{\columnwidth}
\small
\hrule height 0.8pt
\vspace{4pt}
\textbf{Algorithm S1. Training R$^3$-Seg}
\vspace{4pt}\hrule\vspace{4pt}
\textbf{Input:} training data $\mathcal D=\{(x_i,y_i)\}$; training graph $\mathcal G_{\mathrm{tr}}$.\\
\textbf{Initialize:} $\mathbf t_c\leftarrow\operatorname{TextEnc}_{\mathrm{dino.txt}}(c),\ c\in\mathcal C_{\mathrm{tr}}$.\par
\vspace{4pt}
\setlength{\tabcolsep}{0pt}
\renewcommand{\arraystretch}{1.10}
\begin{tabular}{@{}r@{\hspace{6pt}}p{\dimexpr\linewidth-18pt\relax}@{}}
1 & $\mathbf H\leftarrow[\mathbf t_{c_1},\ldots,\mathbf t_{c_K}]^\top$, $K=|\mathcal C_{\mathrm{tr}}|$ \\
2 & \textbf{for each} training epoch \textbf{do} \\
3 & \quad \textbf{for each} minibatch $(x,y)$ from $\mathcal D$ \textbf{do} \\
4 & \qquad $(\bar x,\bar y,\Omega)\leftarrow\operatorname{SharedCropFlip}(x,y)$ \\
5 & \qquad $x^T\leftarrow\operatorname{Normalize}(\bar x)$\newline
    \hspace*{2em}$x^S\leftarrow\operatorname{Normalize}(\operatorname{ColorJitter}(\bar x))$ \\
6 & \qquad $\mathbf H'\leftarrow\operatorname{Aggregate}_\eta(\mathbf H,\mathcal G_{\mathrm{tr}})$ \\
7 & \qquad $z\leftarrow\operatorname{Refine}_\phi(f_\theta(x^S),\mathbf H')$ \\
8 & \qquad $q\leftarrow\operatorname{softmax}_{\mathcal C_{\mathrm{tr}}}(z/\tau)$ \\
9 & \qquad \textbf{without gradients:} \\
10 & \qquad\qquad $z^0\leftarrow\operatorname{Teacher}(x^T)$ \\
11 & \qquad\qquad $q^0\leftarrow\operatorname{stopgrad}\!\left[\operatorname{softmax}_{\mathcal C_{\mathrm{tr}}}(z^0/\tau)\right]$ \\
12 & \qquad $\mathcal L_{\mathrm{seen}}\leftarrow\operatorname{CE}_{\mathrm{seen}}(z,\bar y)$ \\
13 & \qquad $\mathcal L_{\mathrm{KR}}\leftarrow\tau^2\,\operatorname{mean}_{p\in\Omega}D_{\mathrm{KL}}(q^0_p\,\|\,q_p)$ \\
14 & \qquad $\mathcal L\leftarrow\mathcal L_{\mathrm{seen}}+\lambda\mathcal L_{\mathrm{KR}}$ \\
15 & \qquad Update $\theta$, $\eta$, and $\phi$ using $\mathcal L$. \\
16 & \quad \textbf{end for} \\
17 & \textbf{end for} \\
18 & \textbf{Save parameters:} Visual ($\theta$), Aggregate ($\eta$), Refine ($\phi$). \\
\end{tabular}
\vspace{4pt}\hrule height 0.8pt
\end{minipage}
\par\medskip

Further implementation details and training configurations are provided in Appendix~\ref{app:method_details}.

\section{Graph Construction}
\label{app:graph_details}

\subsection{Inductive Graph Construction}
\label{app:inductive_graph}
We construct the inductive training graph with seven seen categories and 27 text-only auxiliary categories. 
These 34 nodes are connected by seven kinds of predicates.
Each triple $(i,r,j)$ is paired with $(j,r^{-1},i)$, yielding 130 directed typed edges from 65 inverse pairs. 
No self-loop is in the graph. Table~\ref{tab:manual_training_edges} provides the node IDs, predicate schema, and complete inverse-pair representatives.

\paragraph{Auxiliary vocabulary similarity audit.}
To provide evidence that our auxiliary vocabulary avoids semantic leakage through close substitution for unseen text names,
we compare the 27 auxiliary and seven seen categories with the same 12 unseen categories 
using frozen 1024-dimensional dino.txt class-name embeddings. 
Table S1 shows that the auxiliary vocabulary yields lower all-pair mean, mean nearest-unseen, and median nearest-unseen cosine similarities
than the seen–unseen baseline, with reductions of 6.88\%, 5.36\%, and 3.24\%, respectively. 
These reductions support our selection principle of avoiding auxiliary categories as direct proxies for unseen targets.

\begin{table}[!ht]
\centering
\caption{Relative reductions in auxiliary--unseen similarity. Each reduction is the seen--unseen statistic minus its auxiliary--unseen counterpart, divided by the seen--unseen statistic and expressed as a percentage.}
\label{tab:aux_similarity_gaps}
\small
\begin{tabular}{lr}
\toprule
Statistic & Reduction \\
\midrule
Mean over all class pairs & $6.88\%$ \\
Mean nearest-unseen similarity & $5.36\%$ \\
Median nearest-unseen similarity & $3.24\%$ \\
\bottomrule
\end{tabular}
\end{table}

\subsection{Transductive Graph Construction}
\label{app:transductive_graph}
The transductive training graph uses seven pixel-supervised seen categories and twelve text-only unseen categories.
Table~\ref{tab:transductive_graph} lists its 19 nodes, eight predicate types, and 92 directed edges (46 inverse pairs).

\subsection{VOC Graph Construction}
\label{app:voc_graph}
In the transfer test from Cityscapes to VOC, we construct a 20-node target graph using the original relation types.
Table~\ref{tab:voc_graph} lists its five predicate types and 72 directed edges (36 inverse pairs).

\section{Training Implementation}
\label{app:method_details}

This section specifies the model configuration, optimization, and paired-view augmentation for the inductive and transductive road-scene models. Both are trained independently from pretrained dino.txt, using the same Cityscapes images and seven-class pixel supervision.

% 配置与重复实验说明紧接本节介绍，避免强制换栏留下大块空白。
\subsection{Model and Training Configuration}
\label{app:implementation_configuration}

Table~\ref{tab:training_configuration} summarizes the network and training hyperparameters shared by both inductive and transductive settings. When applied, photometric augmentation adjusts brightness, contrast, and saturation in that order, with factors sampled independently from the ranges in Table~\ref{tab:training_configuration}.

% 紧凑的 graph 表与双栏参数表共享一页，所有表格字号保持不变。
\clearpage
\onecolumn
\noindent
\begin{minipage}{\textwidth}
\centering
\captionsetup{skip=3pt}
\captionof{table}{Inductive training graph: node IDs and fixed predicate schema (left), and connections between nodes (right).}
\label{tab:kd34_training_nodes}
\label{tab:predicate_schema}
\label{tab:manual_training_edges}
\small
\renewcommand{\arraystretch}{1.06}
\begin{minipage}[t]{0.47\textwidth}
\vspace{0pt}
\centering
\begin{tabular}{@{}r@{\hspace{4pt}}l@{\hspace{14pt}}r@{\hspace{4pt}}l@{}}
\toprule
ID & Category & ID & Category \\
\midrule
\multicolumn{4}{@{}l}{\textit{Seen categories (pixel-supervised)}} \\
0 & road & 1 & sidewalk \\
2 & building & 3 & vegetation \\
4 & sky & 5 & person \\
6 & car & & \\
\midrule
\multicolumn{4}{@{}l}{\textit{Auxiliary categories (text-only)}} \\
7 & ambulance & 21 & bench \\
8 & parking meter & 22 & rack \\
9 & curb & 23 & billboard \\
10 & guard rail & 24 & fire hydrant \\
11 & barrier & 25 & trash can \\
12 & bike lane & 26 & street light \\
13 & crosswalk & 27 & caravan \\
14 & parking area & 28 & trailer \\
15 & rail track & 29 & autorickshaw \\
16 & bridge & 30 & traffic cone \\
17 & tunnel & 31 & roadwork barricade \\
18 & lane marking & 32 & road worker \\
19 & manhole & 33 & arrow board \\
20 & pothole & & \\
\bottomrule
\end{tabular}
\par\vspace{4pt}
\setlength{\tabcolsep}{3pt}
\begin{tabular}{@{}llr@{}}
\toprule
Predicate & Inverse & Edges \\
\midrule
above & below & 4 \\
adjacent\_to & adjacent\_to & 24 \\
below & above & 4 \\
co\_occurs\_with & co\_occurs\_with & 48 \\
on & supports & 20 \\
similar\_to & similar\_to & 10 \\
supports & on & 20 \\
\bottomrule
\end{tabular}
\end{minipage}
\hfill
\begin{minipage}[t]{0.51\textwidth}
\vspace{0pt}
\centering
\small
\setlength{\tabcolsep}{1.5pt}
\renewcommand{\arraystretch}{0.960}
\begin{tabular}{rlr@{\hspace{6pt}}rlr}
\toprule
Source & Predicate & Target & Source & Predicate & Target \\
\midrule
0 & adjacent\_to & 1 & 17 & co\_occurs\_with & 0 \\
0 & below & 6 & 17 & co\_occurs\_with & 15 \\
1 & below & 5 & 18 & on & 0 \\
1 & co\_occurs\_with & 2 & 18 & co\_occurs\_with & 6 \\
2 & adjacent\_to & 1 & 19 & on & 0 \\
2 & below & 4 & 19 & co\_occurs\_with & 32 \\
2 & co\_occurs\_with & 0 & 20 & on & 0 \\
3 & co\_occurs\_with & 2 & 20 & co\_occurs\_with & 31 \\
3 & below & 4 & 21 & on & 1 \\
4 & co\_occurs\_with & 0 & 21 & co\_occurs\_with & 5 \\
5 & on & 1 & 22 & on & 1 \\
5 & co\_occurs\_with & 2 & 23 & adjacent\_to & 0 \\
6 & on & 0 & 24 & on & 1 \\
7 & on & 0 & 25 & on & 1 \\
7 & similar\_to & 6 & 25 & co\_occurs\_with & 5 \\
7 & co\_occurs\_with & 5 & 26 & on & 1 \\
8 & on & 1 & 26 & co\_occurs\_with & 0 \\
8 & adjacent\_to & 0 & 27 & similar\_to & 28 \\
8 & co\_occurs\_with & 6 & 27 & on & 0 \\
9 & adjacent\_to & 0 & 27 & co\_occurs\_with & 6 \\
9 & adjacent\_to & 1 & 28 & on & 0 \\
10 & adjacent\_to & 0 & 29 & on & 0 \\
11 & adjacent\_to & 0 & 29 & similar\_to & 6 \\
12 & adjacent\_to & 0 & 30 & on & 0 \\
13 & on & 0 & 30 & co\_occurs\_with & 32 \\
13 & co\_occurs\_with & 5 & 31 & on & 0 \\
13 & adjacent\_to & 1 & 31 & similar\_to & 11 \\
14 & adjacent\_to & 0 & 31 & co\_occurs\_with & 32 \\
14 & co\_occurs\_with & 6 & 32 & similar\_to & 5 \\
14 & co\_occurs\_with & 8 & 32 & on & 0 \\
15 & co\_occurs\_with & 0 & 33 & adjacent\_to & 0 \\
16 & supports & 0 & 33 & co\_occurs\_with & 31 \\
16 & co\_occurs\_with & 10 &  &  &  \\
\bottomrule
\end{tabular}
\end{minipage}
\end{minipage}
\par\vspace{6pt}
\begin{minipage}{\textwidth}
\centering
\small
\captionsetup{skip=3pt}
\captionof{table}{Network and training hyperparameters shared by both inductive and transductive settings.}
\label{tab:training_configuration}
\setlength{\tabcolsep}{3pt}
\renewcommand{\arraystretch}{1.0}
\begin{minipage}[t]{0.48\textwidth}
\vspace{0pt}
\begin{tabular}{@{}p{0.55\columnwidth}p{0.42\columnwidth}@{}}
\toprule
Hyperparameter & Value \\
\midrule
\multicolumn{2}{@{}l}{\textit{Network}} \\
Class / predicate dimension & 1024 \\
Relation-feature dimension & 64 \\
GAT layers / heads / head dim. & 1 / 4 / 256 \\
ICFM / local hidden channels & 128 / 128 \\
Local / competition resolution & $(H/4)\times(W/4)$ \\
Competition heads & 4 \\
Competition head dimension & 16 \\
Local / competition gate init. & 0 / 0 (learnable) \\
\midrule
\multicolumn{2}{@{}l}{\textit{Optimization}} \\
Optimizer & AdamW \\
Backbone learning rate & $5\times10^{-6}$ \\
Aligned-head learning rate & $10^{-5}$ \\
Added-module learning rate$^{\dagger}$ & $10^{-4}$ \\
Backbone / aligned-head decay & 0.05 / 0.05 \\
\bottomrule
\end{tabular}
\end{minipage}\hfill
\begin{minipage}[t]{0.48\textwidth}
\vspace{0pt}
\begin{tabular}{@{}p{0.55\columnwidth}p{0.42\columnwidth}@{}}
\toprule
Hyperparameter & Value \\
\midrule
\multicolumn{2}{@{}l}{\textit{Optimization (continued)}} \\
Added-module weight decay$^{\dagger}$ & 0.01 \\
Global / per-GPU batch size & 2 / 1 \\
Gradient clipping (L2 norm) & 1.0 \\
Training epochs / updates & 10 / 14,880 \\
\midrule
\multicolumn{2}{@{}l}{\textit{Loss and augmentation}} \\
KR weight $\lambda$ / temperature $\tau$ & 1 / 2 \\
KL temperature scaling & $\tau^2$ \\
Crop $(H\times W)$ / resizing & $448\times896$ / none \\
Shared flip probability & 0.5 \\
Student color probability & 0.5 \\
Brightness / contrast factors & Each $\mathcal U(0.9,1.1)$ \\
Saturation factor & $\mathcal U(0.95,1.05)$ \\
Precision & FP32 \\
Training seeds & See Sec.~\ref{app:repeated_seeds} \\
\bottomrule
\end{tabular}
\end{minipage}
\par\vspace{3pt}
\begin{minipage}{\textwidth}
\footnotesize
$H\times W$ denotes the full-resolution score-map size.
\par $^{\dagger}$Added modules include the relation encoder, GAT, ICFM, local refinement, and category competition.
\end{minipage}
\end{minipage}

% 补充实际 transductive 与 VOC 图表，沿用 inductive 的节点、谓词和边布局。
\clearpage
\input{tables/additional_graphs}

% 多 seed 表并排；下方左栏为重复训练与扰动说明，右栏为绝对分数与失败分析。
\clearpage
\twocolumn[{
\begin{minipage}[t]{0.48\textwidth}
\vspace{0pt}
\centering
\captionof{table}{Three-seed mIoU (\%) under both settings.}
\label{tab:repeat_miou}
\small
\setlength{\tabcolsep}{3pt}
\begin{tabular}{@{}lrrrr@{}}
\toprule
Dataset & \multicolumn{3}{c}{Seed} & Mean $\pm$ SD \\
\cmidrule(lr){2-4}
 & 0 & 20261023 & 20261024 & \\
\midrule
\multicolumn{5}{@{}l}{\textbf{\textit{Inductive}}} \\
Cityscapes & 65.53 & 63.79 & 65.56 & $64.96 \pm 1.01$ \\
ACDC & 56.04 & 57.67 & 58.48 & $57.40 \pm 1.24$ \\
BDD100K & 53.95 & 54.47 & 54.36 & $54.26 \pm 0.28$ \\
Mapillary Vistas & 63.23 & 61.91 & 64.06 & $63.07 \pm 1.09$ \\
Avg. & 59.69 & 59.46 & 60.62 & $59.92 \pm 0.61$ \\
\midrule
\multicolumn{5}{@{}l}{\textbf{\textit{Transductive}}} \\
Cityscapes & 68.29 & 67.46 & 68.07 & $67.94 \pm 0.43$ \\
ACDC & 59.14 & 59.42 & 59.65 & $59.40 \pm 0.25$ \\
BDD100K & 55.54 & 55.72 & 55.60 & $55.62 \pm 0.09$ \\
Mapillary Vistas & 64.99 & 65.01 & 65.92 & $65.31 \pm 0.53$ \\
Avg. & 61.99 & 61.90 & 62.31 & $62.07 \pm 0.21$ \\
\bottomrule
\end{tabular}
\end{minipage}\hfill
\begin{minipage}[t]{0.48\textwidth}
\vspace{0pt}
\centering
\captionof{table}{Seen and unseen mIoU (\%) across the same three runs in each setting.}
\label{tab:repeat_seen_unseen}
\small
\setlength{\tabcolsep}{5pt}
\begin{tabular}{lrr}
\toprule
Dataset & $S$ (mean $\pm$ SD) & $U$ (mean $\pm$ SD) \\
\midrule
\multicolumn{3}{l}{\textbf{\textit{Inductive}}} \\
Cityscapes & $91.49 \pm 0.11$ & $49.49 \pm 1.57$ \\
ACDC & $83.89 \pm 0.75$ & $41.94 \pm 2.15$ \\
BDD100K & $84.32 \pm 0.24$ & $36.72 \pm 0.58$ \\
Mapillary Vistas & $85.72 \pm 0.24$ & $49.85 \pm 1.75$ \\
\midrule
\multicolumn{3}{l}{\textbf{\textit{Transductive}}} \\
Cityscapes & $91.32 \pm 0.16$ & $54.30 \pm 0.61$ \\
ACDC & $83.59 \pm 0.52$ & $45.29 \pm 0.46$ \\
BDD100K & $83.90 \pm 0.19$ & $39.12 \pm 0.25$ \\
Mapillary Vistas & $85.88 \pm 0.39$ & $53.31 \pm 0.99$ \\
\bottomrule
\end{tabular}
\end{minipage}
\vspace{8pt}
}]
\subsection{Repeated Training and Reporting}
\label{app:repeated_seeds}
We train the model with seeds 0, 20261023, and 20261024, starting from the same pretrained weights and keeping all other settings identical. 
The seeds control module initialization, data ordering, and augmentation. 
Table~\ref{tab:repeat_miou} reports the mean and sample standard deviation of mIoU, while Table~\ref{tab:repeat_seen_unseen} summarizes seen and unseen mIoU across the same runs.

\input{photometric_supplement}

\section{Failure Cases}
\label{app:failure_cases}
We examine failures with incomplete or weakly visible object structure amid surrounding objects. Figure~\ref{fig:failure_cases_visibility} shows selected examples from the existing Cityscapes-to-VOC transfer predictions, without VOC fine-tuning.

Across these examples, the target objects are either truncated by the image boundary or blocked by other stuff in the images. 
The remaining visible parts must be distinguished from nearby objects by combining local appearance cues instead of relying solely on continuous object boundaries.

Under these conditions, our model produces fragmented or incomplete masks, failing to recover full target objects. 
Some predictions also extend into neighboring objects, indicating difficulty in separating the target from its surroundings.
These cases suggest that class-level relational context and score refinement remain insufficient when the target object is incomplete. 
More explicit reasoning about object structure and occlusion may help.

% 三张定性图连续展示，统一宽度并保持原始纵横比例。
\clearpage
\onecolumn
\noindent
\begin{minipage}{\textwidth}
\centering
\captionsetup{skip=3pt}
\includegraphics[width=0.90\textwidth]{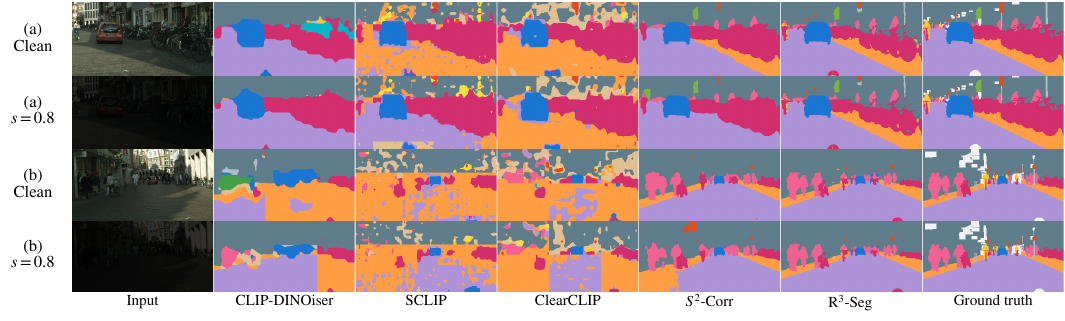}
\captionof{figure}{Qualitative comparison under brightness reduction at $s=0.8$, with clean counterparts.}
\label{fig:supp_brightness}
\par\vspace{6pt}
\includegraphics[width=0.90\textwidth]{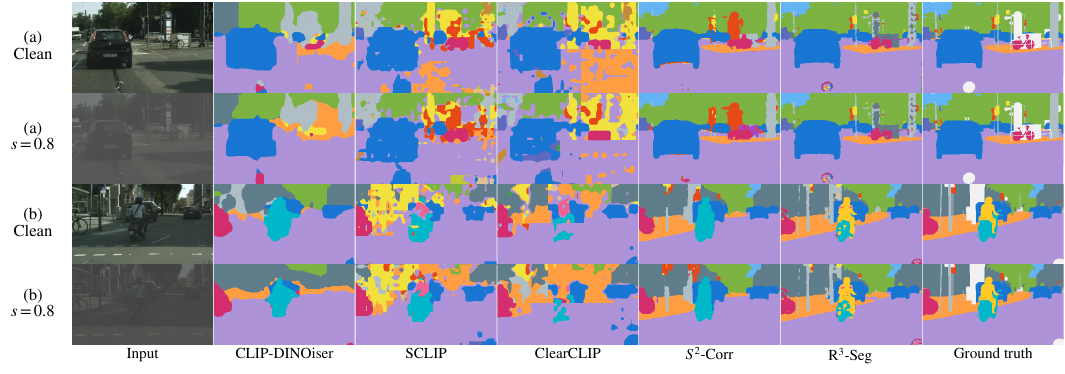}
\captionof{figure}{Qualitative comparison under contrast reduction at $s=0.8$, with clean counterparts.}
\label{fig:supp_contrast}

\par\vspace{6pt}
\includegraphics[width=0.90\textwidth]{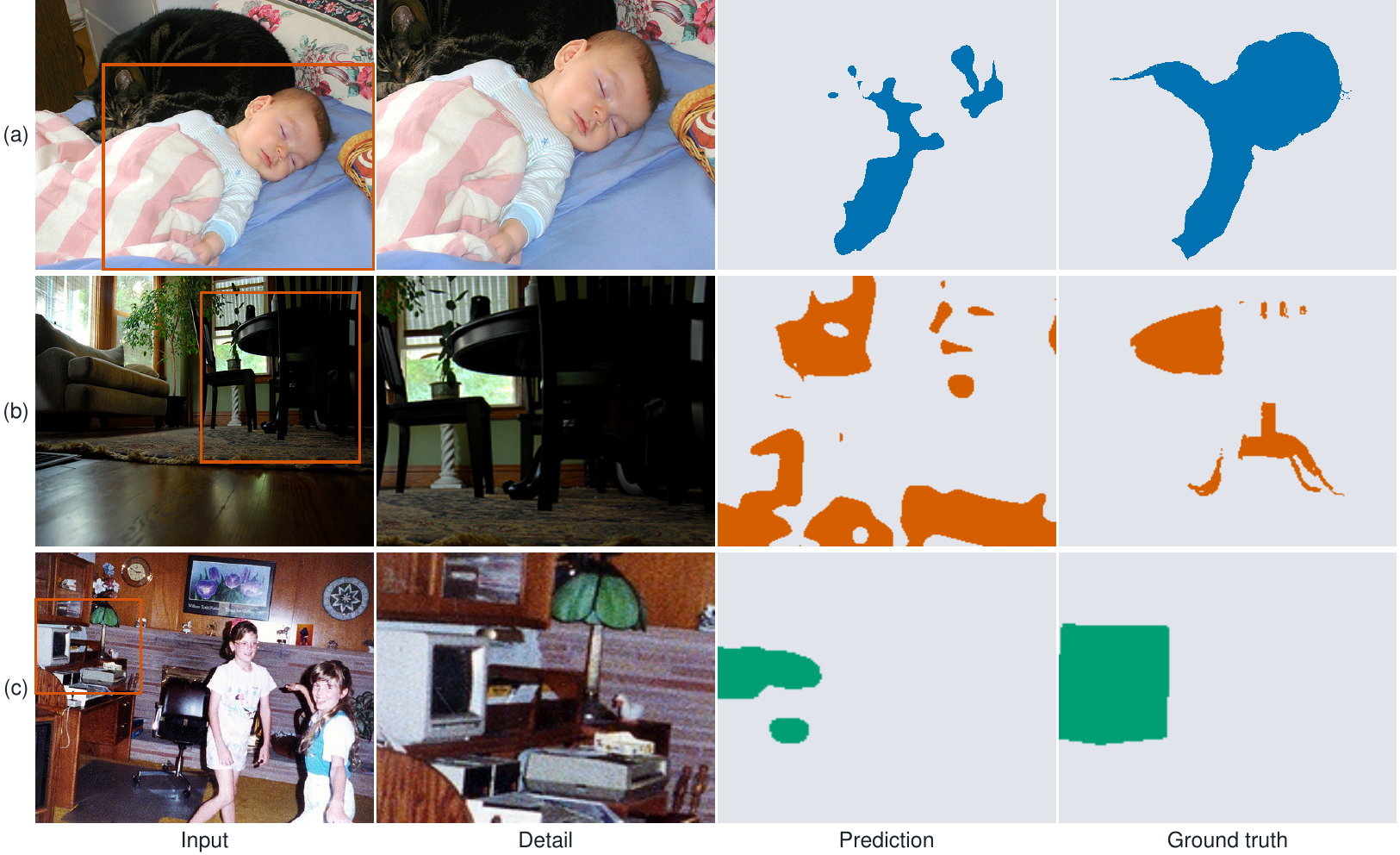}
\captionof{figure}{Failures under limited object visibility. (a) A baby whose body is largely covered by the blanket. (b) A dark table among overlapping chairs. (c) An incomplete monitor truncated by the image boundary.}
\label{fig:failure_cases_visibility}
\end{minipage}

%% file: tables/additional_graphs.tex
% 从实际配置导出；节点 ID 属于各自图，右侧每对互逆边只列一个代表。
\noindent\begin{minipage}{\textwidth}
\centering
\captionsetup{skip=3pt}
\captionof{table}{Transductive training graph: node IDs and fixed predicate schema (left), and connections between nodes (right).}
\label{tab:transductive_graph}
\small
\renewcommand{\arraystretch}{1.06}
\begin{minipage}[t]{0.47\textwidth}
\vspace{0pt}
\centering
\begin{tabular}{@{}r@{\hspace{4pt}}l@{\hspace{14pt}}r@{\hspace{4pt}}l@{}}
\toprule
ID & Category & ID & Category \\
\midrule
\multicolumn{4}{@{}l}{\textit{Seen categories (pixel-supervised)}} \\
0 & road & 10 & sky \\
1 & sidewalk & 11 & person \\
2 & building & 13 & car \\
8 & vegetation &  &  \\
\midrule
\multicolumn{4}{@{}l}{\textit{Unseen categories (text-only)}} \\
3 & wall & 12 & rider \\
4 & fence & 14 & truck \\
5 & pole & 15 & bus \\
6 & traffic light & 16 & train \\
7 & traffic sign & 17 & motorcycle \\
9 & terrain & 18 & bicycle \\
\bottomrule
\end{tabular}
\par\vspace{4pt}
\setlength{\tabcolsep}{3pt}
\begin{tabular}{@{}llr@{}}
\toprule
Predicate & Inverse & Edges \\
\midrule
above & below & 5 \\
adjacent\_to & adjacent\_to & 16 \\
below & above & 5 \\
co\_occurs\_with & co\_occurs\_with & 30 \\
contrasts\_with & contrasts\_with & 16 \\
on & supports & 9 \\
similar\_to & similar\_to & 2 \\
supports & on & 9 \\
\bottomrule
\end{tabular}
\end{minipage}
\hfill
\begin{minipage}[t]{0.51\textwidth}
\vspace{0pt}
\centering
\small
\setlength{\tabcolsep}{1.5pt}
\renewcommand{\arraystretch}{0.960}
\begin{tabular}{rlr@{\hspace{6pt}}rlr}
\toprule
Source & Predicate & Target & Source & Predicate & Target \\
\midrule
0 & adjacent\_to & 1 & 2 & co\_occurs\_with & 8 \\
0 & below & 13 & 2 & co\_occurs\_with & 11 \\
0 & co\_occurs\_with & 2 & 3 & contrasts\_with & 4 \\
0 & co\_occurs\_with & 6 & 4 & adjacent\_to & 9 \\
0 & co\_occurs\_with & 7 & 4 & co\_occurs\_with & 8 \\
0 & co\_occurs\_with & 10 & 5 & co\_occurs\_with & 6 \\
0 & co\_occurs\_with & 16 & 5 & co\_occurs\_with & 7 \\
0 & contrasts\_with & 9 & 6 & co\_occurs\_with & 13 \\
0 & supports & 13 & 6 & contrasts\_with & 7 \\
0 & supports & 14 & 7 & co\_occurs\_with & 14 \\
0 & supports & 15 & 8 & above & 9 \\
0 & supports & 17 & 8 & below & 10 \\
0 & supports & 18 & 8 & on & 9 \\
1 & adjacent\_to & 2 & 11 & co\_occurs\_with & 15 \\
1 & adjacent\_to & 3 & 11 & co\_occurs\_with & 16 \\
1 & adjacent\_to & 5 & 11 & contrasts\_with & 12 \\
1 & adjacent\_to & 7 & 12 & on & 17 \\
1 & adjacent\_to & 9 & 12 & on & 18 \\
1 & below & 11 & 13 & contrasts\_with & 14 \\
1 & co\_occurs\_with & 2 & 13 & contrasts\_with & 15 \\
1 & supports & 11 & 15 & contrasts\_with & 16 \\
2 & adjacent\_to & 3 & 17 & contrasts\_with & 18 \\
2 & below & 10 & 17 & similar\_to & 18 \\
\bottomrule
\end{tabular}
\end{minipage}
\end{minipage}
\par\vspace{12pt}
\noindent\begin{minipage}{\textwidth}
\centering
\captionsetup{skip=3pt}
\captionof{table}{VOC graph: node IDs and fixed predicate schema (left), and connections between nodes (right).}
\label{tab:voc_graph}
\small
\renewcommand{\arraystretch}{1.06}
\begin{minipage}[t]{0.47\textwidth}
\vspace{0pt}
\centering
\begin{tabular}{@{}r@{\hspace{4pt}}l@{\hspace{14pt}}r@{\hspace{4pt}}l@{}}
\toprule
ID & Category & ID & Category \\
\midrule
\multicolumn{4}{@{}l}{\textit{VOC categories (text-only)}} \\
0 & aeroplane & 10 & diningtable \\
1 & bicycle & 11 & dog \\
2 & bird & 12 & horse \\
3 & boat & 13 & motorbike \\
4 & bottle & 14 & person \\
5 & bus & 15 & pottedplant \\
6 & car & 16 & sheep \\
7 & cat & 17 & sofa \\
8 & chair & 18 & train \\
9 & cow & 19 & tvmonitor \\
\bottomrule
\end{tabular}
\par\vspace{4pt}
\setlength{\tabcolsep}{3pt}
\begin{tabular}{@{}llr@{}}
\toprule
Predicate & Inverse & Edges \\
\midrule
adjacent\_to & adjacent\_to & 12 \\
co\_occurs\_with & co\_occurs\_with & 14 \\
on & supports & 15 \\
similar\_to & similar\_to & 16 \\
supports & on & 15 \\
\bottomrule
\end{tabular}
\end{minipage}
\hfill
\begin{minipage}[t]{0.51\textwidth}
\vspace{0pt}
\centering
\small
\setlength{\tabcolsep}{1.5pt}
\renewcommand{\arraystretch}{0.960}
\begin{tabular}{rlr@{\hspace{6pt}}rlr}
\toprule
Source & Predicate & Target & Source & Predicate & Target \\
\midrule
0 & similar\_to & 2 & 8 & adjacent\_to & 15 \\
0 & supports & 14 & 8 & adjacent\_to & 19 \\
1 & adjacent\_to & 6 & 8 & similar\_to & 17 \\
1 & similar\_to & 13 & 8 & supports & 11 \\
1 & supports & 14 & 8 & supports & 14 \\
2 & co\_occurs\_with & 3 & 9 & co\_occurs\_with & 11 \\
3 & supports & 14 & 9 & similar\_to & 12 \\
4 & co\_occurs\_with & 14 & 9 & similar\_to & 16 \\
4 & on & 10 & 10 & supports & 15 \\
5 & similar\_to & 6 & 10 & supports & 19 \\
5 & similar\_to & 18 & 11 & adjacent\_to & 16 \\
5 & supports & 14 & 11 & co\_occurs\_with & 12 \\
6 & adjacent\_to & 13 & 12 & co\_occurs\_with & 16 \\
6 & supports & 14 & 12 & supports & 14 \\
7 & co\_occurs\_with & 17 & 13 & supports & 14 \\
7 & on & 8 & 14 & on & 17 \\
7 & similar\_to & 11 & 14 & on & 18 \\
8 & adjacent\_to & 10 & 17 & co\_occurs\_with & 19 \\
\bottomrule
\end{tabular}
\end{minipage}
\end{minipage}

%% file: photometric_supplement.tex
% 左侧说明与右侧分数表并排；比较图之后接Observed behavior。
\section{Additional Photometric Stress Results}
\label{app:photometric_results}
We supplement the retention curves in Figure~\ref{fig:photometric_stress_curves} with absolute scores and matched qualitative comparisons. 
Brightness and contrast are changed independently using PIL ImageEnhance on RGB images.
As severity $s$ increases, the enhancement factor $1-s$ decreases from 1 (no change) toward 0, producing a stronger reduction in brightness or contrast.

Table~\ref{tab:photometric_absolute} reports absolute mIoU under brightness and contrast reductions, while Figures~\ref{fig:supp_brightness} and~\ref{fig:supp_contrast} compare clean predictions with those at $s=0.8$.

\paragraph{Observed behavior.}
Under brightness reduction, $\mathrm{R}^3$-Seg preserves the sidewalk strip beside parked bicycles in Figure~\ref{fig:supp_brightness}(a) and the road--sidewalk separation in Figure~\ref{fig:supp_brightness}(b). Under contrast reduction, the predictions retain more distinct roadside poles in Figure~\ref{fig:supp_contrast}(a) and distinguish the rider from the motorcycle in Figure~\ref{fig:supp_contrast}(b). These examples illustrate the robustness of $\mathrm{R}^3$-Seg to strong brightness and contrast perturbations.

\newpage
\noindent\begin{minipage}{\columnwidth}
\captionsetup{type=table}
\input{tables/photometric_absolute}
\end{minipage}

%% file: tables/photometric_absolute.tex
\centering
\footnotesize
\setlength{\tabcolsep}{1.8pt}
\caption{Absolute mIoU (\%) for the photometric stress curves.}
\label{tab:photometric_absolute}
\begin{tabular}{@{}lrrrrrr@{}}
\toprule
Method & $s=0$ & $s=0.2$ & $s=0.4$ & $s=0.6$ & $s=0.7$ & $s=0.8$ \\
\midrule
\multicolumn{7}{l}{\textit{Brightness reduction}} \\
\midrule
CLIP-DINOiser & 30.52 & 30.46 & 29.51 & 28.46 & 27.84 & 26.11 \\
SCLIP & 30.91 & 31.05 & 31.21 & 30.57 & 29.79 & 28.56 \\
ClearCLIP & 29.67 & 29.76 & 29.91 & 29.49 & 28.85 & 27.58 \\
$S^2$-Corr & 58.96 & 58.76 & 58.12 & 56.58 & 55.43 & 54.31 \\
$\mathrm{R}^3$-Seg & \textbf{61.26} & \textbf{61.23} & \textbf{61.01} & \textbf{60.55} & \textbf{59.87} & \textbf{58.71} \\
\midrule
\multicolumn{7}{l}{\textit{Contrast reduction}} \\
\midrule
CLIP-DINOiser & 30.52 & 30.47 & 29.70 & 28.43 & 26.74 & 24.02 \\
SCLIP & 30.91 & 31.02 & 31.10 & 30.65 & 30.00 & 28.02 \\
ClearCLIP & 29.67 & 29.57 & 29.49 & 29.25 & 28.86 & 26.79 \\
$S^2$-Corr & 58.96 & 58.71 & 58.46 & 57.23 & 55.22 & 53.02 \\
$\mathrm{R}^3$-Seg & \textbf{61.26} & \textbf{61.18} & \textbf{61.02} & \textbf{60.79} & \textbf{60.20} & \textbf{59.81} \\
\bottomrule
\end{tabular}